\documentclass[letterpaper]{article}
\usepackage[preprint]{aaai2027}
\usepackage[hyphens]{url}
\usepackage{graphicx}
\usepackage{natbib}
\usepackage{caption}
\usepackage{amsmath,amssymb}
\usepackage{booktabs}
\usepackage{pifont}
\usepackage[capitalize]{cleveref}

\definecolor{darkgreen}{RGB}{0,128,0}
\definecolor{orangered}{RGB}{255,69,0}

\title{PuzzleGS: Learning Editable Texture Atlases from\\
Object-Centric 3D Gaussian Splatting}
\author{
    Chengkun Li\corresponding,
    Kai Chen,
    Shi Qiu,
    Jason Ying-Kuen Chan,
    Qi Dou
}
\affiliations{
    The Chinese University of Hong Kong\\
    chengkunli96@gmail.com, \{kaichen, shiqiu, qidou\}@cuhk.edu.hk, jasonchan@ent.cuhk.edu.hk\\[5pt]
    {\small\itshape Accepted at the 41st AAAI Conference on Artificial Intelligence (AAAI-27)}
}

\begin{document}
\pagestyle{plain}

\let\savedTitleSymbols\fnsymbol
\renewcommand{\fnsymbol}[1]{\protect\textdagger}
\maketitle
\thispagestyle{plain}
\let\fnsymbol\savedTitleSymbols

\begin{abstract}
3D Gaussian Splatting (3DGS) supports high-quality reconstruction and real-time rendering, but its appearance is stored in unstructured per-primitive attributes rather than a coherent texture map, making object-level texture editing difficult.
We present \textbf{PuzzleGS}, an editable representation that organizes surface-aligned Gaussians as adaptive puzzle pieces in a shared canonical texture atlas.
Starting from a pretrained 3DGS, we learn a distortion-aware bidirectional mapping between its frozen reconstructed geometry and the atlas domain.
A customized rasterizer performs per-pixel atlas queries within each surfel footprint using a Jacobian-based texture-coordinate approximation.
PuzzleGS factorizes appearance into shared albedo, per-surfel shading, and view-dependent spherical-harmonics residuals, while local alpha textures control surfel support.
A residual surfel layer recovers localized details that are poorly represented by a single atlas.
Texture replacement and painting therefore modify only the global atlas, preserving geometry and the remaining appearance factors without retraining.
Experiments demonstrate more coherent multi-view editing and visibly lower texture distortion than Texture-GS, while retaining rendering fidelity close to reconstruction-oriented Gaussian baselines.

\end{abstract}

\begin{links}
    \textbf{Project page} ---
    \pdfstartlink attr{/Border [0 0 0]} user{/Subtype /Link /A << /S /URI /URI (https://chengkunli96.github.io/PuzzleGS/) >>}\url{https://chengkunli96.github.io/PuzzleGS/}\pdfendlink
\end{links}

\section{Introduction}

Creating and editing 3D assets is central to e-commerce, sketch-based modeling in extended reality~\cite{tong2025ms2mesh}, and virtual environment design~\cite{qiu2025creating}.
Real-time rendering also supports medical visualization~\cite{li2025clipgs} and remote surgical mentoring~\cite{li2024extendedxr}.
Conventional graphics pipelines typically pair polygonal meshes with UV texture atlases~\cite{botsch2010polygon,sander2001texture,levy2002lscm}, explicitly separating geometry from appearance to support efficient rendering and intuitive texture editing.
Yet constructing such structured assets still depends on labor-intensive manual mesh modeling and texture authoring.
Bridging this gap requires a representation that preserves the reconstruction efficiency of learned methods while exposing an explicit appearance interface comparable to a conventional texture atlas.
Such an interface should propagate a single edit consistently across viewpoints.

Recent advances in neural rendering~\cite{mildenhall2020nerf,yu2021plenoctrees,mueller2022instant} offer a promising route to automate this process.
In particular, 3D Gaussian Splatting (3DGS)~\cite{kerbl20233dgs} has become a powerful representation for novel view synthesis, modeling a scene as a collection of anisotropic Gaussian primitives rendered through differentiable splatting.
Surface-oriented variants, such as 2D Gaussian Splatting (2DGS)~\cite{huang20242dgs}, further improve geometric alignment by replacing volumetric Gaussians with planar surfels.
However, their appearance remains encoded primarily in unordered per-primitive attributes, such as spherical harmonics coefficients or learned local features.
Although effective for reconstruction, this design is poorly suited to texture-level editing: changing an object's material requires manipulating many irregularly distributed primitives rather than editing a coherent 2D texture map.
Moreover, because color, shading, and view-dependent effects are entangled in the same primitive attributes, simple texture replacement often destroys shadows and specular cues.
Beyond rendering an edited result, an editable Gaussian representation should expose the texture itself as a reusable asset that can be directly inspected, replaced, or painted.

\begin{figure}[t]
  \centering
  \includegraphics[width=0.98\linewidth]{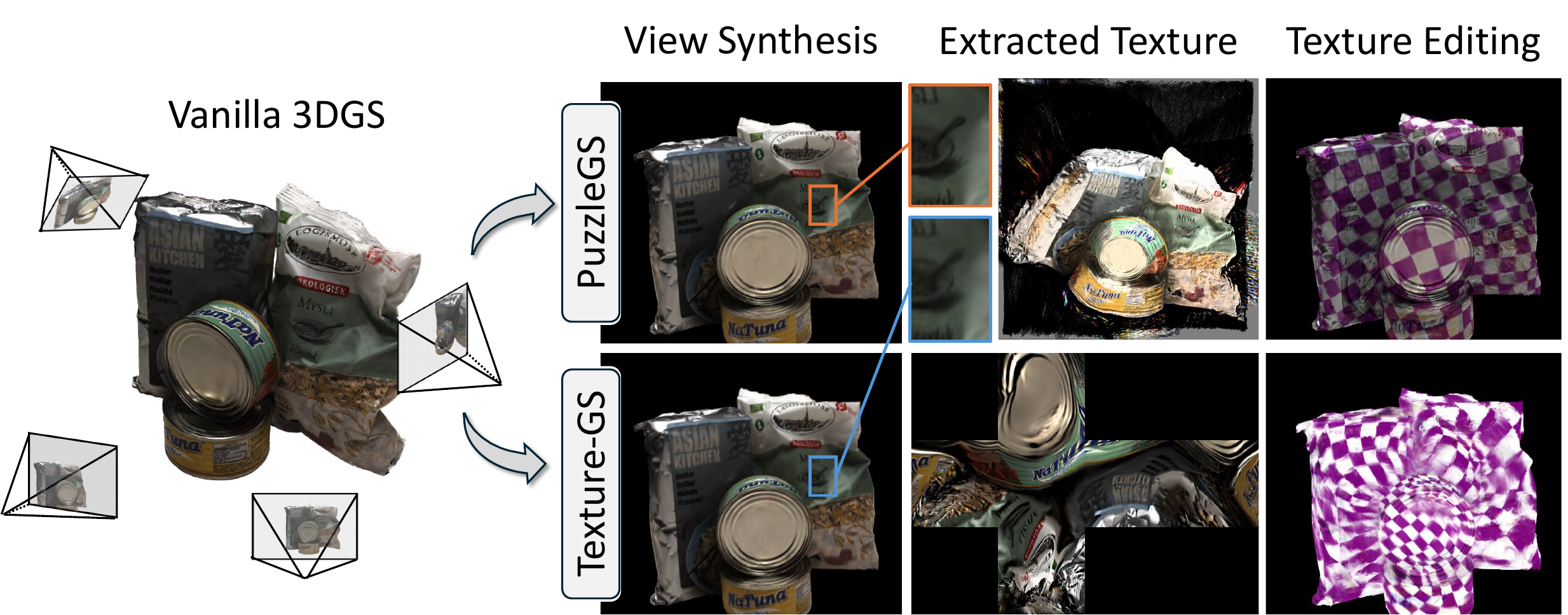}
  \caption{Comparison between PuzzleGS and Texture-GS. PuzzleGS produces a cleaner global texture and more uniform retexturing while preserving novel-view synthesis fidelity and shading cues. Top: PuzzleGS; bottom: Texture-GS.}
  \label{fig:teaser}
\end{figure}

Recent work has begun to explore texture-aware Gaussian representations.
Textured Gaussians~\cite{chao2024textured}, GStex~\cite{gstex2024}, and BBSplat~\cite{svitov2025bbsplat} attach local texture maps to individual primitives, enriching appearance modeling but still lacking a globally shared texture domain.
Texture-GS~\cite{xu2024texturegs} introduces neural UV mapping that associates Gaussian primitives with a shared texture map.
However, its parameterization assumes that the Gaussian surface is topologically equivalent to a sphere, limiting its applicability to objects with non-genus-zero topology.
Besides, mapping diverse object geometries to a unified spherical domain can introduce substantial texture distortion.
The remaining challenge is therefore not merely to attach textures to Gaussian primitives, but to organize their appearance in a coherent, low-distortion domain while retaining the adaptive support of splatting.

To address these limitations, we view each Gaussian surfel as an adaptive puzzle piece whose effective shape is controlled by a local alpha texture.
A learned UV parameterization arranges these pieces in a shared 2D domain, where they collectively form a coherent, editable texture.
Building on this view, we present \textbf{PuzzleGS}, an editable Gaussian representation for object-centric scenes.
PuzzleGS first learns a distortion-aware bidirectional mapping from frozen pretrained 3DGS geometry and then uses the inverse mapping to initialize surface-aligned Gaussian surfels.
Each editable surfel queries a shared albedo texture at every ray--surfel intersection while retaining local shading and view-dependent residuals as separate factors.
A residual surfel layer further models localized reconstruction errors that are difficult to represent through the shared texture.
Retexturing therefore modifies only the global texture, leaving geometry and the remaining appearance factors unchanged.

Our key contributions are summarized as follows:
\begin{itemize}
    \item We introduce PuzzleGS, a puzzle-inspired Gaussian surfel representation that organizes unstructured primitives as adaptive pieces within a shared texture domain.
    \item PuzzleGS represents globally editable albedo in a coherent canonical texture and separates it from local opacity, shading, and view-dependent appearance, enabling direct object-level editing in 2D.
    \item Experiments demonstrate coherent texture replacement and local editing with visibly lower distortion than Texture-GS, while retaining competitive novel-view synthesis quality.
\end{itemize}
\section{Related Work}

\begin{figure*}[t]
  \centering
  \includegraphics[width=0.95\linewidth]{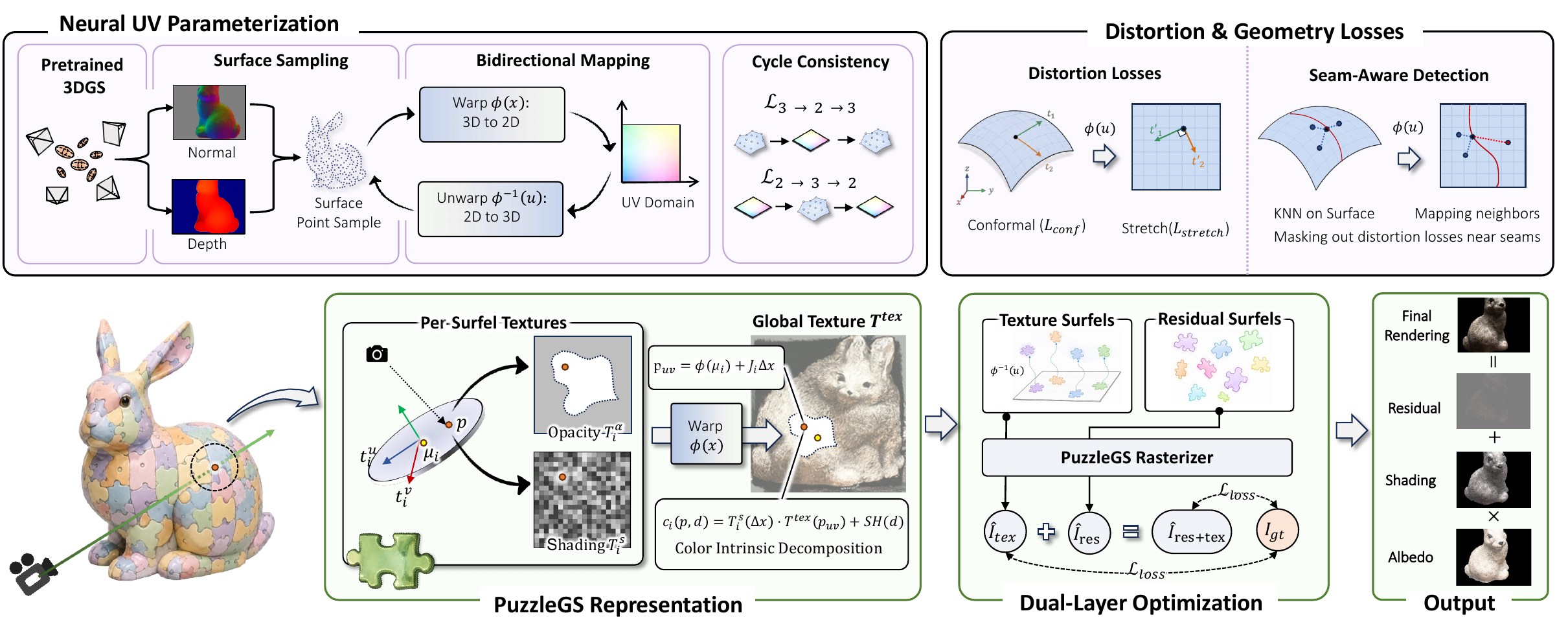}
  \caption{Overview of the two-stage PuzzleGS pipeline. Stage~1 freezes pretrained 3DGS geometry and learns a distortion-aware bidirectional mapping between sampled surface points and a canonical 2D texture domain. Stage~2 optimizes texture surfels with shared editable albedo, per-surfel alpha and shading textures, and SH residuals, before introducing residual surfels for localized reconstruction errors. Both layers are composited by our customized rasterizer.}
  \label{fig:pipeline}
\end{figure*}

\subsection{Gaussian Splatting and Textured Primitives}

3D Gaussian Splatting (3DGS)~\cite{kerbl20233dgs} represents a scene with anisotropic Gaussian primitives and achieves high-quality real-time rendering through differentiable splatting. Surface-oriented variants such as 2D Gaussian Splatting (2DGS)~\cite{huang20242dgs} replace volumetric Gaussians with planar surfels to improve geometric alignment, while subsequent methods address anti-aliasing~\cite{yu2024mipsplatting}, structured scene representation~\cite{lu2024scaffold}, progressive reconstruction~\cite{cheng2024gaussianpro}, compression~\cite{fan2024lightgaussian}, surface reconstruction~\cite{guedon2024sugar}, and endoscopic reconstruction~\cite{li2025gsr2}. Their appearance, however, is still encoded primarily by per-primitive spherical harmonics or learned features, making coherent texture-level editing difficult.

Textured primitive representations increase local appearance capacity by assigning spatially varying attributes to each primitive. Textured Gaussians~\cite{chao2024textured} equip individual Gaussians with learnable alpha, RGB, or RGBA maps, while BBSplat~\cite{svitov2025bbsplat} uses textured planar billboards whose alpha maps control their effective shapes. Related methods~\cite{gstex2024,hdgs2024,younes2025texturesplat} likewise employ trainable local textures. Although these designs improve reconstruction quality and primitive expressivity, their textures remain independently attached to individual primitives rather than organized in a shared object-level domain. PuzzleGS instead represents Gaussian surfels within a common texture space, enabling coherent editing through a single global texture.

\subsection{Appearance Editing for 3D Representations}

Explicit 2D texture domains provide a natural interface for consistent appearance editing. Classical mesh methods construct such domains through distortion-aware surface parameterization and atlas generation~\cite{sander2001texture,levy2002lscm,sheffer2005abf,botsch2010polygon}. Neural approaches extend this idea beyond conventional meshes: NeuTex~\cite{xiang2021neutex} learns texture coordinates for volumetric neural rendering, Nuvo~\cite{srinivasan2024nuvo} parameterizes irregular 3D representations, and Flatten Anything~\cite{zhang2024flatten} learns bidirectional maps without surface supervision. Neural Textures~\cite{thies2019neuraltextures} use learned maps as scene-attached appearance buffers, while Layered Neural Atlases~\cite{kasten2021layered} propagate edits through a shared atlas domain. Mesh-based methods such as NeuMesh~\cite{yang2022neumesh}, TEXTure~\cite{richardson2023texture}, and Paint3D~\cite{zeng2024paint3d} further demonstrate controllable object editing through explicit texture maps. These methods establish the value of a coherent 2D editing space, but they are not designed for unstructured Gaussian primitives.

Language guides both open-vocabulary 3D segmentation~\cite{zhu2025cos3d} and appearance editing of neural radiance fields~\cite{haque2023instructnerf2nerf} or Gaussian primitives~\cite{chen2024gaussianeditor}. Inverse-rendering methods instead support relighting through material and illumination decomposition~\cite{gao2023relightable,jiang2024gaussianshader,liang2024gsir}. Texture-GS~\cite{xu2024texturegs}, the closest work to ours, learns a neural UV mapping that associates Gaussian surfels with a shared texture map. UVGS~\cite{rai2025uvgs} projects unstructured Gaussians onto spherical UV maps to obtain a structured representation. In contrast, PuzzleGS learns a distortion-regularized canonical texture domain from frozen 3DGS geometry and separates its globally editable texture from local appearance factors, without prescribing a spherical parameterization.

\section{Method}
\label{sec:method}

Given $K$ calibrated RGB images $\{\mathbf{I}_k\}_{k=1}^{K}$ of a bounded object, our goal is to reconstruct a Gaussian representation that supports high-fidelity novel-view synthesis and direct texture-map editing.
An appearance edit should require modifying only a global texture atlas $\mathbf{T}^{\mathrm{tex}}$, while preserving the reconstructed geometry and the remaining appearance factors.

PuzzleGS follows the two-stage pipeline illustrated in \cref{fig:pipeline}.
In the first stage, we freeze a pretrained 3DGS reconstruction~\cite{kerbl20233dgs} and learn a bidirectional neural UV parameterization between its geometry and a normalized 2D atlas domain.
In the second stage, the learned inverse mapping initializes a surface-aligned Gaussian representation inspired by 2DGS~\cite{huang20242dgs}, which we optimize for editable appearance modeling.
Our representation factorizes appearance into a shared albedo atlas, per-surfel shading, and view-dependent residuals.
The optimization procedure is detailed in the Optimization subsection.

\subsection{Neural UV Parameterization}
\label{sec:uv_param}

Unlike meshes, 3D Gaussian primitives are unstructured and lack a canonical surface parameterization.
We freeze the geometry of a pretrained 3DGS and learn a continuous bidirectional mapping between its reconstructed surface and a normalized 2D atlas.
The forward warp $\phi\!: \mathbb{R}^3 \to [-1,1]^2$ maps surface points to UV coordinates, while the inverse warp $\phi^{-1}\!: [-1,1]^2 \to \mathbb{R}^3$ maps UV samples back to the surface.
Following FlattenAnything~\cite{zhang2024flatten}, we optimize both warps using cycle consistency, distortion regularization, and geometric coverage, yielding an object-level parameterization for subsequent atlas-based rendering.

\subsubsection{Surface Sampling from Frozen Geometry.}
At each UV-training iteration, we render depth and normal maps from the frozen pretrained 3DGS and sample valid foreground pixels.
Unprojecting each sampled pixel with its depth yields a 3D surface point $\mathbf{x}_i$, which is paired with its rendered normal $\mathbf{n}_i$ to form $N$ training pairs $\{(\mathbf{x}_i, \mathbf{n}_i)\}_{i=1}^{N}$ for the UV networks.

\begin{figure*}[!t]
  \centering
  \includegraphics[width=0.98\textwidth]{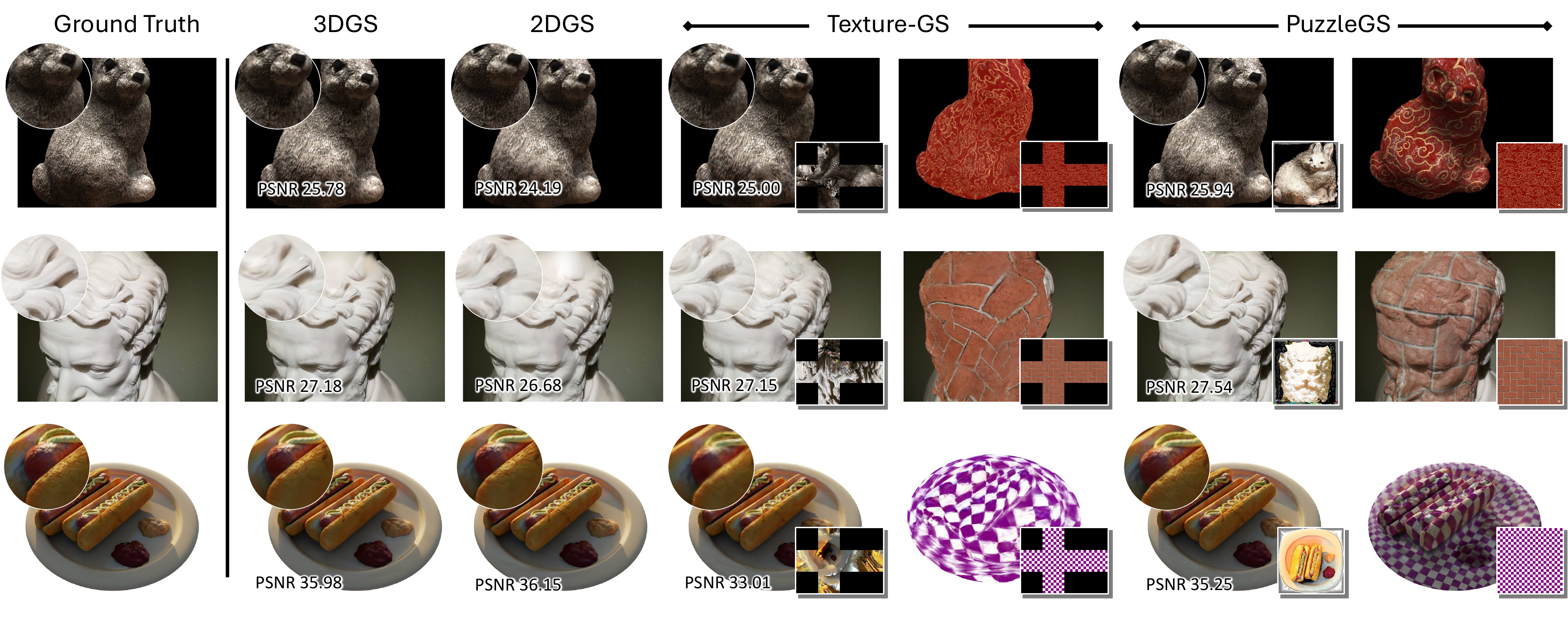}
  \caption{Qualitative comparison of novel-view synthesis and retexturing. From top to bottom, the rows show scenes from DTU, BlendedMVS, and NeRF Synthetic (Blender), respectively. We compare the ground truth with renderings from 3DGS, 2DGS, Texture-GS, and PuzzleGS. For Texture-GS and PuzzleGS, each group additionally shows the result after texture replacement; the insets highlight local details and the textures used for editing. PuzzleGS preserves reconstruction details while producing more coherent, lower-distortion retexturing across datasets.}
  \label{fig:nvs_visual}
\end{figure*}

\begin{table*}[thp]
  \centering
  {\small
    \setlength{\tabcolsep}{1mm}
    \begin{tabular*}{\textwidth}{@{\extracolsep{\fill}}lcc ccc cccc cccc@{}}
      \toprule
      & & & \multicolumn{3}{c}{DTU}
          & \multicolumn{4}{c}{BlendedMVS}
          & \multicolumn{4}{c}{Blender} \\
      \cmidrule(lr){4-6}\cmidrule(lr){7-10}\cmidrule(l){11-14}
      Method & Edit? & Tex. Dist.
        & PSNR$\uparrow$ & SSIM$\uparrow$ & LPIPS$\downarrow$
        & PSNR$\uparrow$ & SSIM$\uparrow$ & LPIPS$\downarrow$ & L1$\downarrow$
        & PSNR$\uparrow$ & SSIM$\uparrow$ & LPIPS$\downarrow$ & L1$\downarrow$ \\
      \midrule
      3DGS & \ding{55} & -- & 30.30 & 0.9113 & 0.1434
        & 23.486 & 0.8811 & 0.1313 & 0.02997
        & 35.348 & 0.9852 & 0.0112 & 0.00433 \\
      2DGS & \ding{55} & -- & 28.89 & 0.8839 & 0.1540
        & 23.665 & 0.8312 & 0.2188 & 0.03172
        & 33.842 & 0.9750 & 0.0235 & 0.00567 \\
      \midrule
      Texture-GS & \ding{51} & High & 29.51 & 0.8992 & 0.1443
        & 23.608 & 0.8549 & 0.1369 & 0.03124
        & 33.098 & 0.9721 & 0.0211 & 0.00626 \\
      \textbf{PuzzleGS (Ours)} & \ding{51} & Low & 30.08 & 0.9099 & 0.1196
        & 23.618 & 0.8677 & 0.1404 & 0.03004
        & 33.189 & 0.9768 & 0.0183 & 0.00597 \\
      \bottomrule
    \end{tabular*}
  }
  \caption{Texture editability, texture distortion, and novel-view synthesis quality. We use the single-chart variant of PuzzleGS on DTU and the four-chart variant on BlendedMVS and Blender.}
  \label{tab:nvs_comparison}
\end{table*}

\subsubsection{Bidirectional Cycle Consistency.}
To make the learned maps mutually consistent, we enforce cycle consistency in both directions:
\begin{align}
  \mathcal{L}_{3 \to 2 \to 3} &=
  \tfrac{1}{N}\textstyle\sum_{i=1}^{N}
  \bigl\|\mathbf{x}_i - \phi^{-1}(\phi(\mathbf{x}_i))\bigr\|^2, \nonumber\\
  \mathcal{L}_{2 \to 3 \to 2} &=
  \tfrac{1}{M}\textstyle\sum_{j=1}^{M}
  \bigl\|\mathbf{u}_j - \phi(\phi^{-1}(\mathbf{u}_j))\bigr\|^2,
  \label{eq:cycle}
\end{align}
where $\{\mathbf{x}_i\}$ are surface points from rendered depth maps, and $\{\mathbf{u}_j\}$ are uniformly sampled UV coordinates.
The 3D-to-UV-to-3D term anchors the atlas to the observed surface, while the UV-to-3D-to-UV term discourages unused or collapsed atlas regions.

\subsubsection{Distortion Losses.}
\label{sec:distortion}

A useful atlas should preserve local texture orientation while keeping area distortion bounded.
For each surface sample $\mathbf{x}_i$, we estimate the $2 \times 2$ tangent-plane Jacobian $\mathbf{J}^{\tau}_i$ of $\phi$ by finite differences and compute its singular values $\sigma_1 \geq \sigma_2 > 0$:
\begin{align}
  \mathcal{L}_{\text{conf}} &=
  \Bigl(\log \frac{\sigma_1}{\sigma_2}\Bigr)^{\!2}, \nonumber\\
  \mathcal{L}_{\text{stretch}} &=
  \Bigl(\log \sqrt{\sigma_1 \sigma_2} - \log \sigma_{\text{target}}\Bigr)^{\!2}.
  \label{eq:conformal}
\end{align}
The conformal term encourages equal singular values and therefore locally angle-preserving maps.
The stretch term controls area change by driving the geometric mean toward a target scale $\sigma_{\text{target}}$.
Both distortion terms are averaged over non-seam surface samples.

Near UV seams, nearby 3D points may map to distant UV locations, causing unstable local Jacobians.
We identify such samples by measuring the maximum UV-space distance among each point's $K$ nearest neighbors in 3D:
\begin{equation}
  d_i^{\max} = \max_{k=1,\dots,K} \bigl\|\phi(\mathbf{x}_i) - \phi(\mathbf{x}_{i_k})\bigr\|_2.
  \label{eq:seam_detect}
\end{equation}
Samples with $d_i^{\max} > \tau$ are treated as seam points and excluded only from the local distortion losses, while remaining supervised by the cycle and coverage terms.
This keeps the parameterization globally constrained without forcing local smoothness across chart discontinuities.

\subsubsection{Surface Regularization.}
To anchor the inverse warp to the reconstructed 3DGS surface, we minimize the Chamfer distance~\cite{fan2017chamfer} between the reconstructed point cloud $\mathcal{P}$ and 3D points obtained by mapping uniformly sampled UV coordinates through $\phi^{-1}$:
\begin{align}
  \mathcal{L}_{\text{CD}} &=
  \mathrm{CD}\bigl(\{\phi^{-1}(\mathbf{u}_j)\}_{j=1}^{M}, \mathcal{P}\bigr), \nonumber\\
  \mathcal{L}_{\text{n-align}} &=
  \tfrac{1}{N}\sum_{i=1}^{N}
  \bigl(1 - |\langle \hat{\mathbf{n}}_i, \mathbf{n}_i \rangle|\bigr),
  \label{eq:geometry_losses}
\end{align}
Here, $\hat{\mathbf{n}}_i$ is the unit normal induced by the local derivatives of $\phi^{-1}$.
In practice, we assign a small weight to $\mathcal{L}_{\text{n-align}}$ to prevent severe local surface flips.

\subsubsection{Total Loss for UV Parameterization.}
The UV objective combines cycle, coverage, distortion, and normal-alignment terms:
\begin{equation}
  \begin{aligned}
  \mathcal{L}_{\text{UV}} ={}&
  \lambda_{\text{cyc}}
  \bigl(\mathcal{L}_{3 \to 2 \to 3} + \mathcal{L}_{2 \to 3 \to 2}\bigr)
  + \lambda_{\text{CD}}\mathcal{L}_{\text{CD}} \\
  &+ \lambda_{\text{conf}}\mathcal{L}_{\text{conf}}
  + \lambda_{\text{str}}\mathcal{L}_{\text{stretch}}
  + \lambda_{\text{n}}\mathcal{L}_{\text{n-align}},
  \end{aligned}
  \label{eq:uv_objective}
\end{equation}

\subsection{Puzzle Gaussian Splatting}
\label{sec:rendering}

Building on the learned UV parameterization, PuzzleGS constructs an editable Gaussian surfel representation initialized on the pretrained 3DGS geometry.
Each surfel carries local alpha and shading textures and queries a shared albedo atlas $\mathbf{T}^{\text{tex}}$, while a per-surfel SH residual models view-dependent appearance.
This factorization enables global texture editing while preserving local shading and view-dependent cues.
We next describe the surfel representation and atlas-based rendering.

\subsubsection{Local Alpha and Shading Textures.}
\label{sec:per_surfel_tex}

To model spatially varying per-surfel attributes, each Gaussian surfel uses a shading texture $\boldsymbol{T}^{s}_i$ for texture-independent shading and an alpha texture $\boldsymbol{T}^{\alpha}_i$ for opacity.
Under our PuzzleGS formulation, this opacity pattern determines the effective shape of the corresponding puzzle piece.
Following 2DGS~\cite{huang20242dgs}, let $\mathbf{p}$ denote the intersection of a camera ray with surfel $i$, and let $(u,v)$ be its corresponding normalized local coordinates.
Bilinearly sampling the two local textures at $(u,v)$ gives the opacity and shading at $\mathbf{p}$:
\begin{equation}
  \alpha_i(\mathbf{p}) = \sigma\!\left(\boldsymbol{T}^{\alpha}_i(u,v)\right),
  \qquad
  s_i(\mathbf{p}) = \sigma\!\left(\boldsymbol{T}^{s}_i(u,v)\right),
  \label{eq:alpha_texture}
\end{equation}
where $\sigma(\cdot)$ denotes the sigmoid activation.
The learnable alpha texture replaces the fixed Gaussian opacity profile, while $s_i(\mathbf{p})$ captures spatially varying shading within each surfel, decoupled from the editable albedo atlas.

\subsubsection{Global Texture.}
\label{sec:uv_interpolation}

The global texture $\mathbf{T}^{\text{tex}} \in \mathbb{R}^{H_{\text{tex}} \times W_{\text{tex}} \times 3}$ serves as a shared, editable albedo atlas.
To query this atlas at a ray--surfel intersection $\mathbf{p}$ without evaluating $\phi$ per pixel, we follow the texture-coordinate approximation of Texture-GS~\cite{xu2024texturegs}:
\begin{equation}
  \mathbf{p}_{\mathrm{tex}} \approx
  \phi(\boldsymbol{\mu}_i)
  + \mathbf{J}^{\phi}_i(\mathbf{p}-\boldsymbol{\mu}_i),
  \quad \text{where} \quad
  \mathbf{J}^{\phi}_i =
  \left.\frac{\partial\phi}{\partial\mathbf{x}}\right|_{\boldsymbol{\mu}_i}.
  \label{eq:taylor_uv}
\end{equation}
Here, $\boldsymbol{\mu}_i$ is the Gaussian surfel center, while $\mathbf{J}^{\phi}_i \in \mathbb{R}^{2\times3}$ denotes its texture-coordinate Jacobian and remains frozen during appearance optimization.
Motivated by intrinsic image decomposition~\cite{bell2014intrinsic}, we factorize the rendered color into shared albedo, per-surfel shading, and a view-dependent residual.
Our custom CUDA rasterizer evaluates $\mathbf{p}_{\mathrm{tex}}$ at each ray--surfel intersection, bilinearly samples the atlas, and computes
\begin{equation}
  \mathbf{c}_i(\mathbf{p}, \mathbf{d}) =
  s_i(\mathbf{p})
  \sigma\!\left(\mathbf{T}^{\text{tex}}(\mathbf{p}_{\mathrm{tex}})\right)
  + \mathbf{r}^{\text{SH}}_i(\mathbf{d}),
  \label{eq:factorized_render}
\end{equation}
where $\mathbf{r}^{\text{SH}}_i(\mathbf{d})$ is a low-order spherical-harmonics residual for view-dependent effects.
The per-pixel atlas query supports continuous texture variation within each surfel footprint.
During retexturing, only $\mathbf{T}^{\text{tex}}$ is modified, while $\boldsymbol{T}^{s}_i$ and the SH coefficients remain fixed to preserve shading and view-dependent appearance.

\begin{figure}[!t]
  \centering
  \includegraphics[width=0.96\linewidth]{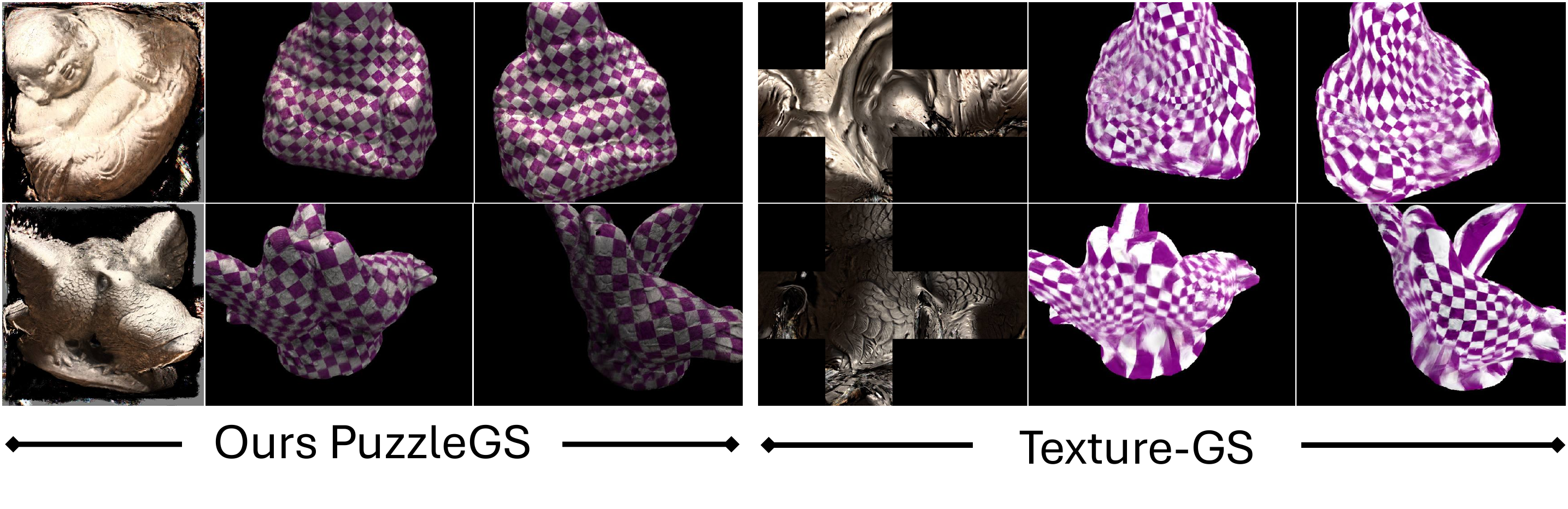}
  \caption{Multi-view texture swapping comparison. PuzzleGS yields more coherent retexturing than Texture-GS while preserving geometry and shading.}
  \label{fig:texture_swap}
  \par\medskip

  \includegraphics[width=0.96\linewidth]{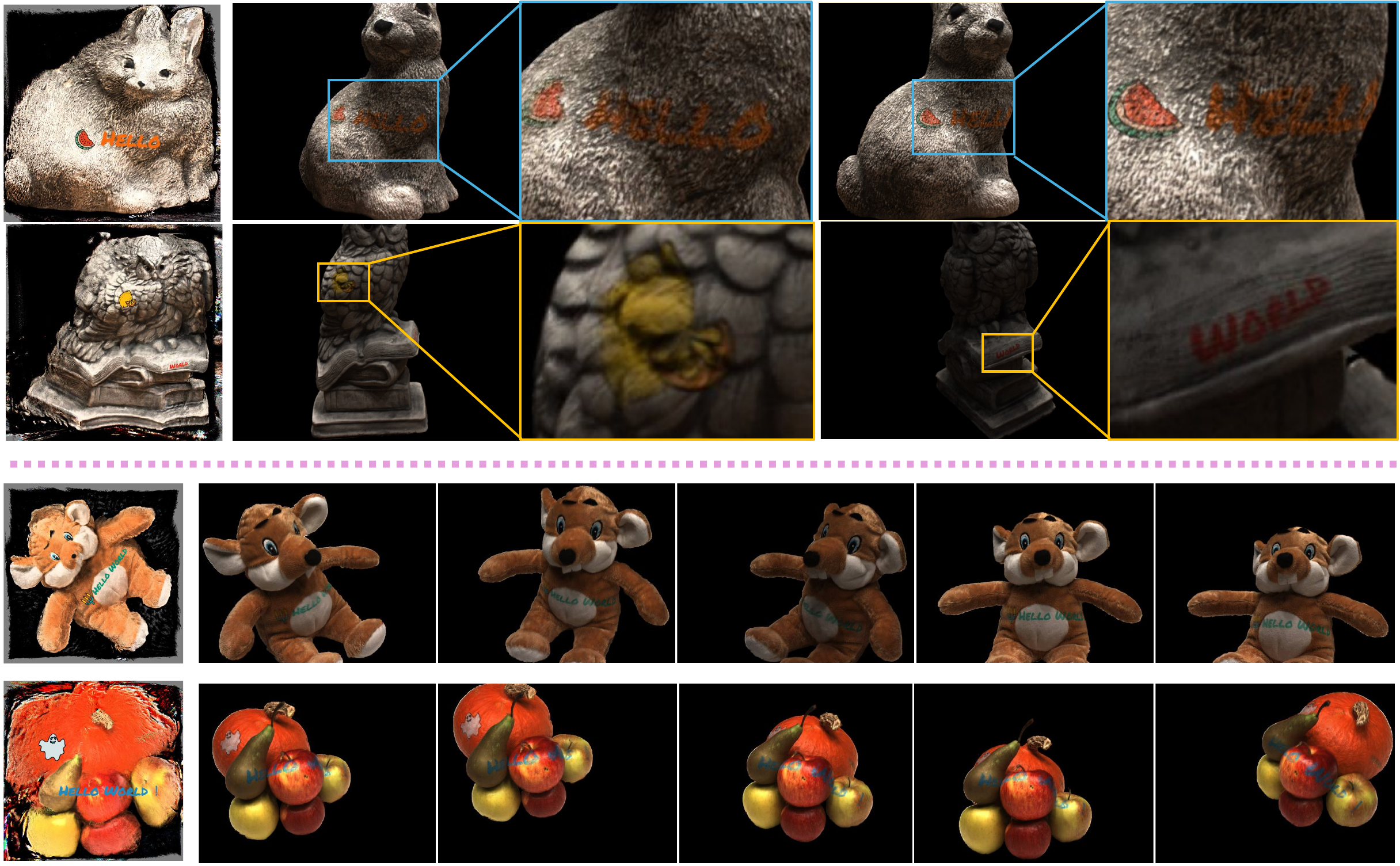}
  \caption{Multi-view texture editing with PuzzleGS. Texture-map edits remain consistent across viewpoints.}
  \label{fig:edit_dtu}
  \par\medskip

  \includegraphics[width=0.96\linewidth]{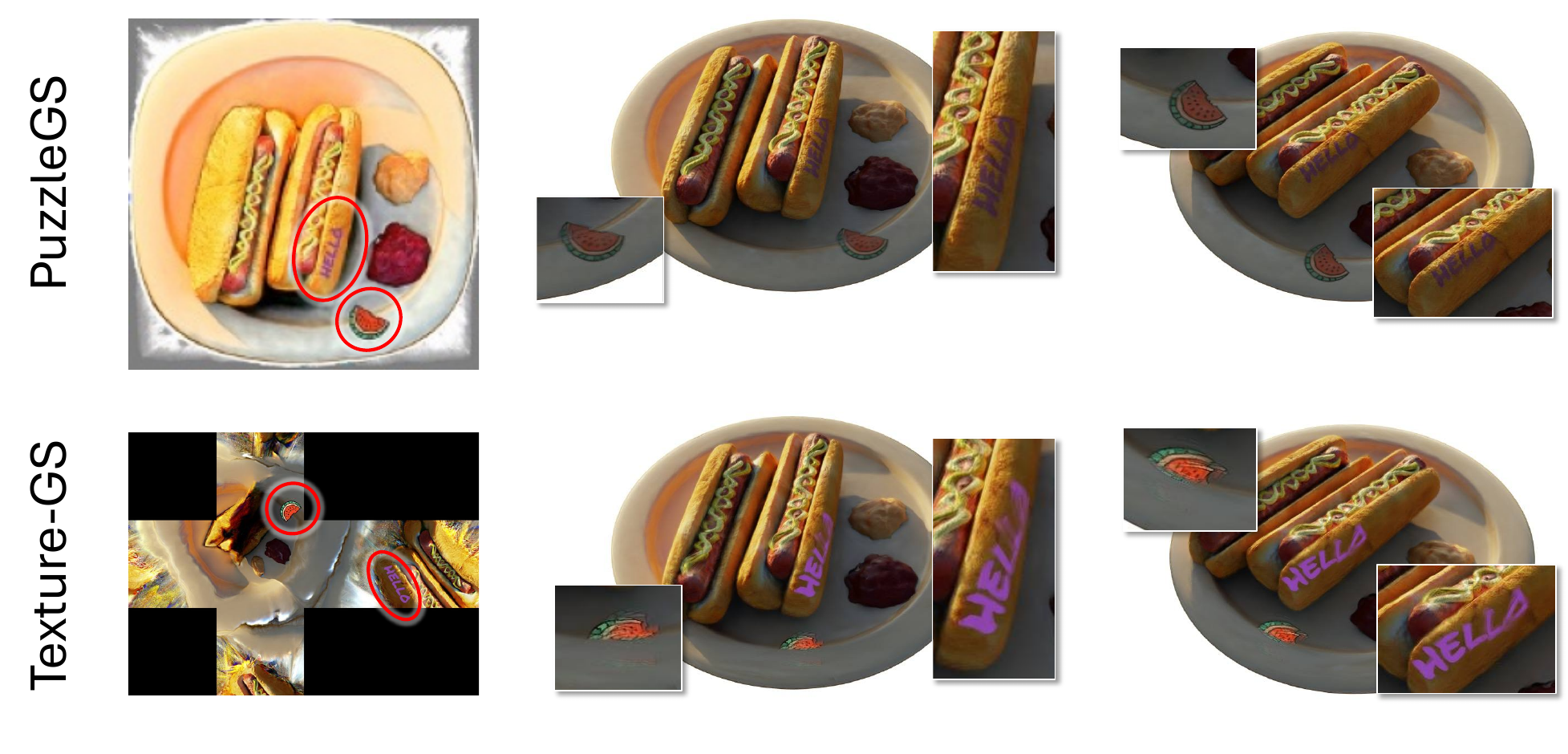}
  \caption{Texture-editing comparison. PuzzleGS produces more coherent edits with less distortion than Texture-GS.}
  \label{fig:edit_comparison}
\end{figure}

\subsubsection{Dual-Layer Surfel Architecture.}
\label{sec:dual_layer}

A shared atlas may underfit regions with unreliable UV mappings, such as seams and thin structures.
We therefore use two surfel sets: editable texture surfels $\mathcal{N}_{\text{tex}}$, which follow \cref{eq:factorized_render}, and residual surfels $\mathcal{N}_{\text{res}}$, which use local RGB textures $\boldsymbol{T}^{c}_i \in \mathbb{R}^{3 \times H_s \times W_s}$ with the same learnable alpha parameterization.
Once the texture layer converges, we freeze it and introduce the residual layer to model localized reconstruction errors.
Both sets are jointly depth-sorted and alpha-composited:
\begin{equation}
  \mathbf{C}(\mathbf{p})
  = \sum_{i \in \mathcal{N}}
  \mathbf{c}_i(\mathbf{p},\mathbf{d}) \, \alpha_i(\mathbf{p}) T_i,
  \label{eq:compositing}
\end{equation}
where $\mathcal{N}=\mathcal{N}_{\text{tex}}\cup\mathcal{N}_{\text{res}}$ and $T_i$ denotes the accumulated transmittance before surfel $i$.
The per-surfel color is
\begin{equation}
  \mathbf{c}_i =
  \left\{
  \begin{array}{@{}l@{\;}l@{}}
      s_i(\mathbf{p})
      \sigma\!\left(\mathbf{T}^{\text{tex}}(\mathbf{p}_{\mathrm{tex}})\right)
      + \mathbf{r}^{\text{SH}}_i(\mathbf{d}),
    & i \in \mathcal{N}_{\text{tex}} \\[2pt]
      \sigma\!\left(\boldsymbol{T}^{c}_i(u,v)\right)
      + \mathbf{r}^{\text{SH}}_i(\mathbf{d}),
    & i \in \mathcal{N}_{\text{res}}
  \end{array}
  \right.
  \label{eq:layer_color}
\end{equation}
Separate index ranges allow our CUDA rasterizer to evaluate both color models in a single pass.

\subsection{Optimization}
\label{sec:losses}

\subsubsection{Surfel Initialization.}
At the beginning of representation optimization, we initialize the editable surfels from the learned inverse warp $\phi^{-1}$.
We uniformly sample UV coordinates $\{\mathbf{u}_i\}$ and set each surfel center to $\boldsymbol{\mu}_i=\phi^{-1}(\mathbf{u}_i)$.
To initialize its major and minor axes, we map two orthogonal UV offsets around $\mathbf{u}_i$ through $\phi^{-1}$; the resulting 3D displacement directions define the in-plane orientation, while their magnitudes determine the corresponding axis scales.

\subsubsection{Two-Phase Optimization.}
\label{sec:hierarchical}

We freeze $\phi$ and $\phi^{-1}$ and optimize the appearance representation in two phases.
Phase~1 jointly optimizes the texture surfels and the global atlas $\mathbf{T}^{\text{tex}}$, establishing a coherent editable appearance through the factorization in \cref{eq:factorized_render}.
In Phase~2, we freeze the entire texture layer and clone its surfels to initialize $\mathcal{N}_{\text{res}}$.
Each local RGB texture is initialized from the atlas--shading prediction at the corresponding surfel center, preserving the Phase~1 rendering at initialization.
We then optimize only the residual layer to recover localized errors without altering the global editable appearance.

\subsubsection{Training Losses.}
We supervise rendering with the standard L1 + D-SSIM photometric loss~\cite{kerbl20233dgs}:
\begin{equation}
  \ell(\hat{\mathbf{I}}, \mathbf{I}) =
  (1-\lambda_{\text{ssim}}) \|\hat{\mathbf{I}} - \mathbf{I}\|_1
  + \lambda_{\text{ssim}} (1 - \mathrm{SSIM}(\hat{\mathbf{I}}, \mathbf{I})).
  \label{eq:photo_loss}
\end{equation}
We apply this loss to three rendered outputs:
\begin{equation}
  \mathcal{L}_{\text{color}} =
  \lambda_{\text{base}}\ell(\hat{\mathbf{I}}_{\text{base}}, \mathbf{I})
  + \lambda_{\text{tex}}\ell(\hat{\mathbf{I}}_{\text{tex}}, \mathbf{I})
  + \ell(\hat{\mathbf{I}}_{\text{final}}, \mathbf{I}),
  \label{eq:rgb_loss}
\end{equation}
Here, $\hat{\mathbf{I}}_{\text{base}}$ contains the atlas--shading product, $\hat{\mathbf{I}}_{\text{tex}}$ adds the SH residual, and $\hat{\mathbf{I}}_{\text{final}}$ includes both surfel layers.
The final term is enabled only in Phase~2.
During texture-layer optimization, we additionally use a mean-shading regularizer:
\begin{equation}
  \begin{aligned}
    \mathcal{L}_{\text{shading}}
    &= \left(\mathbb{E}_i[\sigma(\boldsymbol{T}^{s}_i)] - 0.5\right)^2, \\
    \mathcal{L}
    &= \mathcal{L}_{\text{color}}
    + \lambda_{\text{s}}\mathcal{L}_{\text{shading}}.
  \end{aligned}
  \label{eq:final_loss}
\end{equation}
This term discourages the local shading textures from absorbing albedo.

\section{Experiments}
\label{sec:experiments}

\subsection{Experimental Setup}

\subsubsection{Dataset.}
We evaluate PuzzleGS on 20 object-centric scenes, including 10 from DTU~\cite{jensen2014large}, 5 from BlendedMVS~\cite{yao2020blendedmvs}, and 5 from NeRF Synthetic (Blender)~\cite{mildenhall2020nerf}.
For all evaluated scenes, foreground objects are isolated using object masks before reconstruction and evaluation.
The DTU results in \cref{tab:nvs_comparison,tab:uv_quality} use the single-chart formulation described in \cref{sec:method}.
We also evaluate a four-chart variant for novel-view synthesis on BlendedMVS and Blender.

\begin{table}[!t]
  \centering
  {\small
    \setlength{\tabcolsep}{1mm}
    \begin{tabular*}{\columnwidth}{@{\extracolsep{\fill}}lrrr@{}}
      \toprule
      Metric & Texture-GS & UVGS & PuzzleGS (Ours) \\
      \midrule
      Overlap / occupied $\downarrow$ & 6.96\% & 15.98\% & \textbf{1.77\%} \\
      Orientation anomaly $\downarrow$ & 8.31\% & 17.85\% & \textbf{2.19\%} \\
      Occupancy $\uparrow$ & \textbf{85.57\%} & 53.21\% & 52.51\% \\
      Conformal distortion $\downarrow$ & 0.92 & 1.09 & \textbf{0.36} \\
      Norm. area distortion $\downarrow$ & 0.84 & 0.95 & \textbf{0.39} \\
      \bottomrule
    \end{tabular*}
  }
  \caption{UV mapping quality averaged over ten DTU scenes.}
  \label{tab:uv_quality}
\end{table}

\begin{table}[!t]
  \centering
  {\small
    \begin{tabular*}{\columnwidth}{@{\extracolsep{\fill}}l|cccc@{}}
      \toprule
      Configuration & PSNR$\uparrow$ & SSIM$\uparrow$ & LPIPS$\downarrow$ & L1$\downarrow$ \\
      \midrule
      w/o Alpha Texture & 29.32 & 0.9011 & 0.1296 & 0.0135 \\
      w/o Residual Surfels & 29.71 & 0.8980 & 0.1268 & 0.0132 \\
      w/o Shading Texture & 28.73 & 0.8886 & 0.1449 & 0.0155 \\
      w/o SH Residual & 29.83 & 0.9031 & 0.1203 & 0.0129 \\
      w/o Shading Reg. & 29.87 & 0.9044 & \textbf{0.1188} & 0.0127 \\
      \midrule
      Full Model & \textbf{30.08} & \textbf{0.9099} & 0.1196 & \textbf{0.0123} \\
      \bottomrule
    \end{tabular*}
  }
  \caption{Component ablation on DTU evaluated with novel-view synthesis metrics. Shading Reg. denotes $\mathcal{L}_{\text{shading}}$.}
  \label{tab:ablation}
\end{table}

\begin{figure}[!t]
  \centering
  \includegraphics[width=0.98\columnwidth]{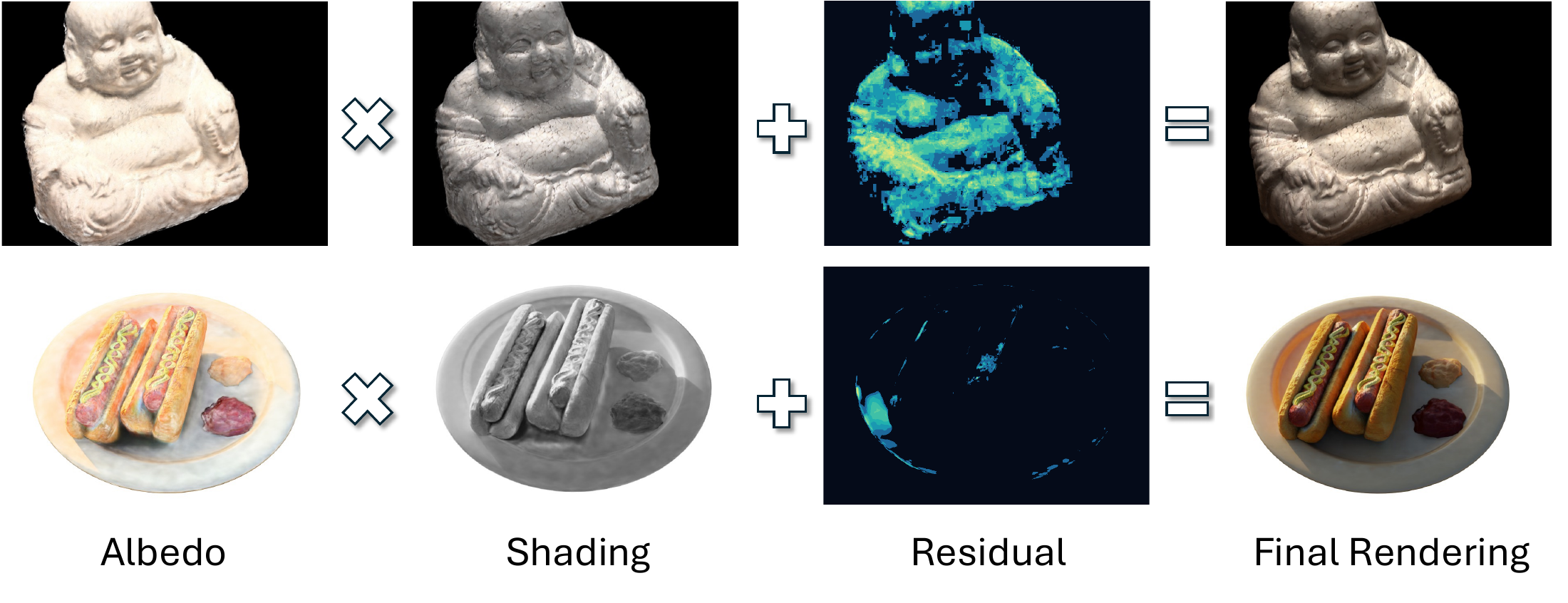}
  \caption{PuzzleGS combines albedo, shading, and a signed residual as $\mathbf{I}_{\mathrm{final}}=\mathbf{I}_{\mathrm{albedo}}\odot\mathbf{I}_{\mathrm{shading}}+\mathbf{R}$. For display only, we map each pixel's largest absolute RGB deviation $d$ from mid-gray (127) in the 8-bit residual image to $\log_2(1+d)/5$. Brighter colors indicate larger residuals.}
  \label{fig:image_intrinsic_decomp}
\end{figure}

\subsubsection{Baselines and Metrics.}
We use 3DGS~\cite{kerbl20233dgs} and 2DGS~\cite{huang20242dgs} as non-editable reconstruction baselines.
Texture-GS~\cite{xu2024texturegs} supports direct texture replacement in a shared texture space.
We exclude GStex~\cite{gstex2024}, HDGS~\cite{hdgs2024}, and TextureSplat~\cite{younes2025texturesplat} from the editing comparison because they do not expose a single replaceable atlas.
We report PSNR, SSIM, and LPIPS on held-out views for all three datasets, and L1 on BlendedMVS and NeRF Synthetic.

For each DTU scene, we fuse training-view depth maps into a reference mesh shared by all methods.
We compute five UV metrics per scene and give each scene equal weight.
To measure atlas coverage, we subdivide each triangle once and rasterize the mapped triangles at $1024^2$ texels per chart.
We count how many triangles cover each texel center.
\emph{Occupancy} is the fraction of all allocated texels covered at least once.
\emph{Overlap} is the fraction of occupied texels covered more than once.
These counts span all six cubemap faces for Texture-GS and a single chart for each of the other methods.

At each reference triangle's centroid, we estimate the tangent-plane Jacobian $J$ of the UV map by finite differences.
Let $\sigma_1\geq\sigma_2>0$ be its singular values and $\langle\cdot\rangle_A$ the mean weighted by 3D triangle area.
We measure \emph{conformal distortion} by $\langle\log(\sigma_1/\sigma_2)\rangle_A$.
We define \emph{normalized area distortion} as the mean absolute deviation $\langle|a-\langle a\rangle_A|\rangle_A$ of the log area scale $a=\log|\det J|$.
Centering $a$ removes the effect of uniform scaling.
Within each connected component, we sum the 3D triangle areas separately for positive and negative $\det J$.
To obtain the \emph{orientation anomaly} rate, we sum the smaller area from each component and divide by the total surface area. This rate flags potential foldovers.

\subsection{Texture Editing and Rendering Fidelity}
\label{sec:editing}

\subsubsection{UV Parameterization.}
We evaluate PuzzleGS, Texture-GS, and UVGS~\cite{rai2025uvgs} on the same DTU meshes.
For Texture-GS, we use its native cubemap and evaluate the learned mapping in FP32.
UVGS targets 3D generation and compression, so we extract only its continuous spherical projection for this comparison.
As shown in \cref{tab:uv_quality}, PuzzleGS has the lowest mean overlap and orientation anomaly rate and the lowest conformal and normalized area distortion.
Texture-GS has the highest occupancy, but this metric alone cannot distinguish unique coverage from overlap.

\subsubsection{Texture Editing.}
We edit only the global atlas $\mathbf{T}^{\mathrm{tex}}$, keeping geometry, alpha and shading textures, and SH coefficients fixed.
Replacing the atlas changes surface color across views while preserving the original shadows (\cref{fig:texture_swap}).
Both texture replacement and local painting remain spatially consistent across novel views (\cref{fig:edit_comparison,fig:edit_dtu}).
Compared with Texture-GS, PuzzleGS exhibits less stretching and fragmentation on irregular surfaces.
The UV metrics in \cref{tab:uv_quality} help explain these results.
When two surface regions share a texel, painting one can also change the other.
Even without overlap, a small circular mark in the atlas can appear elliptical on the surface if the UV map scales the two tangent directions unequally.

\subsubsection{Rendering Fidelity.}
Rendering quality is evaluated as a complementary criterion rather than the primary objective of PuzzleGS.
Native 3DGS serves as a reconstruction-oriented reference without the requirement of exposing an editable texture domain.
Despite reorganizing implicit per-primitive appearance into a coherent and factorized atlas, PuzzleGS retains rendering fidelity close to 3DGS and outperforms Texture-GS on the reported reconstruction metrics, as shown in \cref{tab:nvs_comparison,fig:nvs_visual}.
Thus, the explicit editing interface introduces only a modest trade-off relative to the reconstruction-oriented 3DGS baseline.

\subsubsection{Efficiency.}
PuzzleGS remains suitable for interactive rendering, although its explicit editing interface introduces additional computation and storage through per-pixel atlas sampling, local textures, and the residual surfel layer.

\subsection{Ablation Analysis}
\label{sec:ablation}

\subsubsection{Shading and Albedo.}
Removing the shading texture causes the largest drop in PSNR on DTU (1.35\,dB, \cref{tab:ablation}).
Without this component, the atlas absorbs view-independent illumination, so replacing it also removes shadows.
Storing shading separately from albedo (\cref{fig:image_intrinsic_decomp}) preserves these cues during editing.
The shading regularizer encourages this separation without requiring physically accurate intrinsic decomposition.
It slightly improves PSNR and SSIM, although omitting it yields the lowest LPIPS.

\subsubsection{Alpha and Residuals.}
Alpha textures let each surfel adapt its visible support near object boundaries and overlapping structures.
Removing them reduces PSNR by 0.76\,dB.
Residual surfels compensate for regions poorly covered by the atlas, while the SH residual models view-dependent color within the editable layer.
Removing either residual reduces PSNR by less than 0.4\,dB.
Omitting residual surfels degrades all four metrics more than omitting the SH residual.
For example, SSIM falls from 0.9099 to 0.8980 without residual surfels and to 0.9031 without the SH residual.

\FloatBarrier
\subsection{Limitations and Future Work}
\label{sec:failure_cases}

\subsubsection{Training Time.}
On DTU, training takes 88.18 minutes on average for PuzzleGS and 54.00 minutes for Texture-GS (\cref{tab:training_time}).
Most of the cost comes from UV optimization, which requires Jacobians of both warp networks for distortion regularization and FastKNN searches for seam detection.
Faster appearance optimization (11.34 vs.\ 37.03 minutes) offsets part of this cost.
Once the atlas is learned, texture replacement and painting require no retraining.

\begin{table}[!t]
  \centering
  {\small
    \begin{tabular*}{\columnwidth}{@{\extracolsep{\fill}}l|cccc@{}}
      \toprule
      Method & Init. & UV & App. & Total \\
      \midrule
      Texture-GS~\cite{xu2024texturegs} & 7.08 & 9.88 & 37.03 & 54.00 \\
      PuzzleGS & 7.08 & 69.75 & 11.34 & 88.18 \\
      \bottomrule
    \end{tabular*}
  }
  \caption{Average training time on DTU. Init. denotes 3DGS pretraining, UV denotes joint optimization of the UV warp $\phi$ and inverse warp $\phi^{-1}$, and App. denotes optimization of the PuzzleGS appearance representation. All times are reported in minutes.}
  \label{tab:training_time}
\end{table}

\begin{figure}[!t]
  \centering
  \includegraphics[width=0.98\columnwidth]{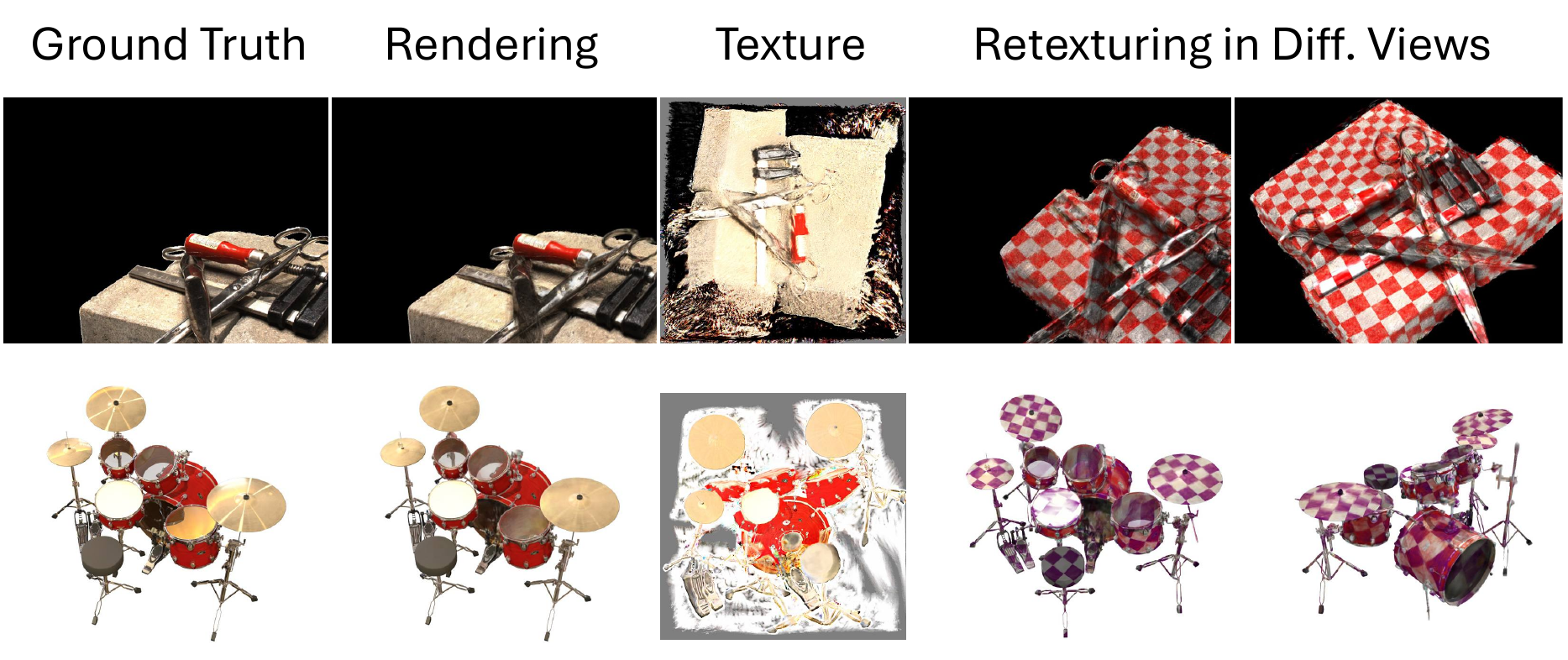}
  \caption{Failure cases for objects with non-genus-zero topology. A single UV chart can become distorted or discontinuous, producing inconsistent retexturing across viewpoints.}
  \label{fig:failure_cases}
\end{figure}

\subsubsection{Topological Failure Cases.}
On objects with nonzero genus, a single chart can introduce seams, overlap, or severe distortion (\cref{fig:failure_cases}).
Residual surfels can preserve reconstruction quality in poorly parameterized regions.
These surfels lie outside the editable atlas, so parts of the original texture can remain visible after replacement.
The four-chart results on BlendedMVS and Blender in \cref{tab:nvs_comparison} measure rendering fidelity only.
How to place chart boundaries to limit distortion and keep edits continuous across seams remains an open question.

\FloatBarrier
\section{Conclusion}
\label{sec:conclusion}

We introduced PuzzleGS, an object-level Gaussian representation that reorganizes 3DGS appearance into a coherent, editable texture atlas.
It learns a distortion-aware bidirectional UV parameterization from frozen geometry and uses per-pixel atlas sampling to preserve continuous texture variation.
Its factorized appearance separates globally editable albedo from local shading and view-dependent residuals, while alpha textures and residual surfels retain spatial adaptivity and reconstruction fidelity.
Experiments demonstrate consistent multi-view texture editing, lower visible distortion than Texture-GS, and rendering quality close to reconstruction-oriented Gaussian baselines.
The learned atlas adds one-time optimization but requires no retraining for subsequent edits.
For objects with complex topology, a remaining challenge is to reduce distortion while keeping texture edits consistent across charts.

\section*{Acknowledgments}
The work described in this paper was supported by the Research Grants Council of the Hong Kong Special Administrative Region, China, under Project T45-401/22-N.

\clearpage
\bibliography{references}

\end{document}